%% file: main.tex
\documentclass[10pt,twocolumn,letterpaper]{article}
\usepackage[pagenumbers]{cvpr}
\usepackage[T1]{fontenc}
\usepackage{graphicx,booktabs,amsmath,amssymb,placeins}
\usepackage[breaklinks,colorlinks,allcolors=blue]{hyperref}
\title{AG-SDM: Aquascape generation based on stable diffusion model with low-rank adaptation}
\author{Muyang Zhang\textsuperscript{1,2}\quad
Jinming Yang\textsuperscript{1,2}\quad
Yuewei Xian\textsuperscript{3}\quad
Wei Li\textsuperscript{1,2}\\[0.25em]
Jiaming Gu\textsuperscript{1,2}\quad
Weiliang Meng\textsuperscript{1,2,*}\quad
Jiguang Zhang\textsuperscript{1,2,*}\quad
Xiaopeng Zhang\textsuperscript{1,2}\\[0.45em]
\small\textsuperscript{1}School of Artificial Intelligence, University of Chinese Academy of Sciences, Beijing, China\\
\small\textsuperscript{2}State Key Laboratory of Multimodal Artificial Intelligence Systems,\\
\small Institute of Automation, Chinese Academy of Sciences, Beijing, China\\
\small\textsuperscript{3}College of Aerospace Technology and Engineering, National University of Defense Technology, Changsha, China\\[0.35em]
\small\textsuperscript{*}Correspondence: \texttt{weiliang.meng@ia.ac.cn}, \texttt{jiguang.zhang@ia.ac.cn}}
\hypersetup{pdftitle={AG-SDM: Aquascape generation based on stable diffusion model with low-rank adaptation},pdfauthor={Muyang Zhang, Jinming Yang, Yuewei Xian, Wei Li, Jiaming Gu, Weiliang Meng, Jiguang Zhang, Xiaopeng Zhang}}
\begin{document}
\maketitle
\input{sections/abstract}
\input{sections/introduction}
\input{sections/related}

\input{sections/method}

\input{sections/experiments}

\input{sections/analysis}

\input{sections/conclusion}
\FloatBarrier
{\small\input{sections/references}}
\section*{Publication Information}
\noindent Computer Animation and Virtual Worlds, 2024, 35(3), e2252.
\url{https://doi.org/10.1002/cav.2252}. Received 29 April 2024; accepted 1 May 2024.
\textcopyright{} 2024 John Wiley \& Sons Ltd.
\input{sections/biographies}

\end{document}

%% file: sections/abstract.tex
\begin{abstract}
As an amalgamation of landscape design and ichthyology, aquascape endeavors to create visually captivating aquatic environments imbued with artistic allure. Traditional methodologies in aquascape, governed by rigid principles such as composition and color coordination, may inadvertently curtail the aesthetic potential of the landscapes. In this paper, we propose Aquascape Generation based on Stable Diffusion Models (AG-SDM), prioritizing aesthetic principles and color coordination to offer guiding principles for real artists in Aquascape creation. We meticulously curated and annotated three aquascape datasets with varying aspect ratios to accommodate diverse landscape design requirements regarding dimensions and proportions. Leveraging the Fr\'{e}chet Inception Distance (FID) metric, we trained AGFID for quality assessment. Extensive experiments validate that our AG-SDM excels in generating hyper-realistic underwater landscape images, closely resembling real flora, and achieves state-of-the-art performance in aquascape image generation.
\end{abstract}
\par\medskip\noindent\textbf{Keywords:} Aquascaping, ControlNet, diffusion model, LoRA

%% file: sections/introduction.tex
\section{Introduction}
\begin{figure}[!t]
\centering
\includegraphics[width=0.93\linewidth,height=0.79\textheight,keepaspectratio]{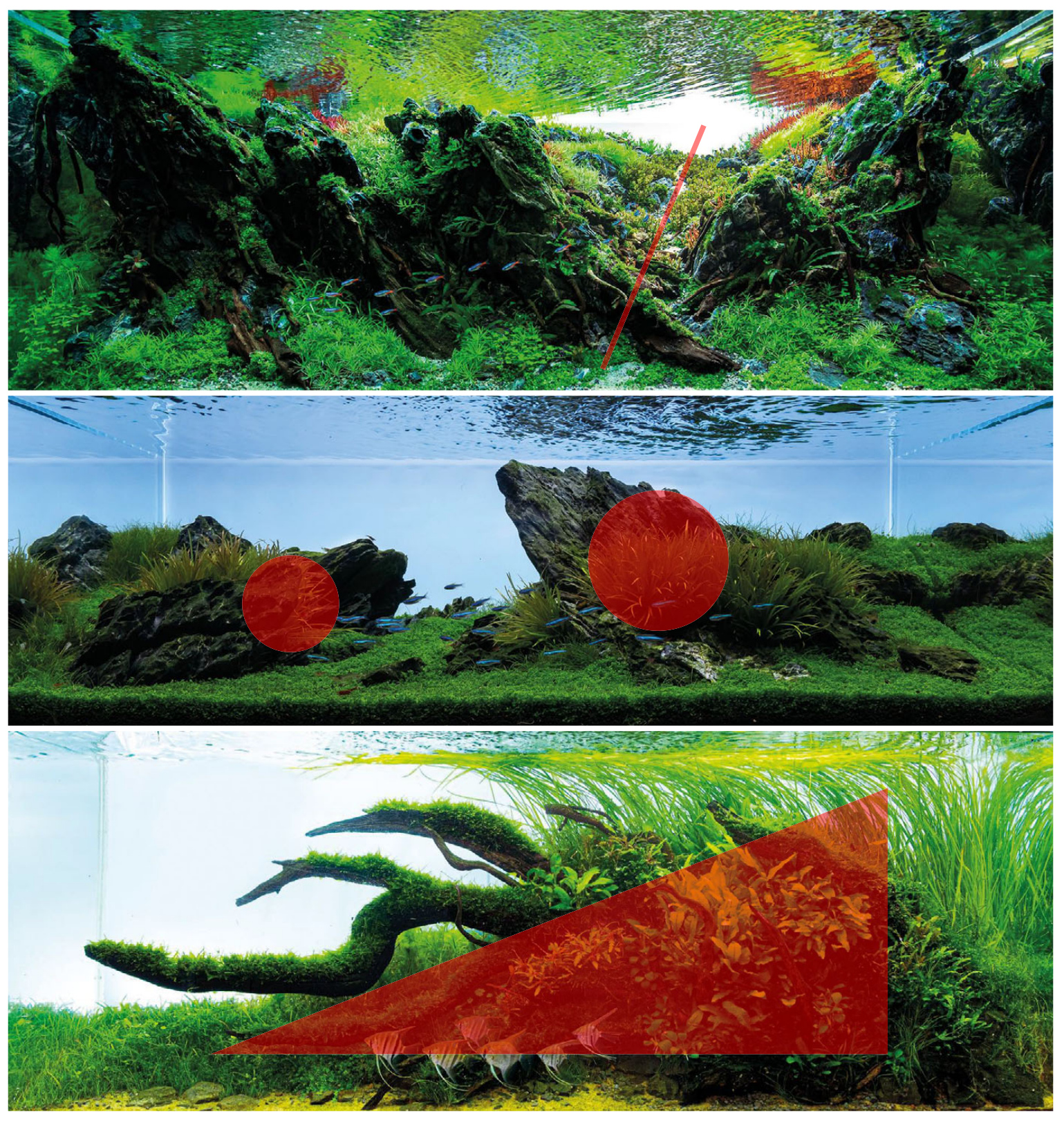}
\caption{Three fundamental compositions frequently utilized in aquascaping: (a) line composition, (b) point composition, and (c) graphic composition. These compositions play pivotal roles in harmonizing the visual arrangement and directing the viewer's attention.}\label{fig:1}
\end{figure}

Aquascaping~\cite{ref1} is a technique to create visually captivating and artistic effects (Figure~\ref{fig:1}), which seamlessly blends elements of landscape design and ichthyology, in order to create an aquatic environment distinguished by allure and harmony beyond its basic function as a habitat for aquatic flora and fauna. This is achieved through intentional arrangement, thoughtful embellishments, and meticulous plant selection. Various aquascape styles, such as Dutch, Japanese, natural, rock formation, jungle, biotope, and pardalium, highlight the diversity in this art form with the aim of creating artistic aquatic landscapes. While traditional aquascaping adheres to specific stylistic principles, like maintaining a consistent depth of field and carefully choosing plant combinations, these conventions may limit its artistic potential. Recently, Diffusion Model (DM)~\cite{ref2} provides an feasible image generation techniques for artistic guidance, particularly in aquascaping. Leveraging this stable diffusion model, we systematically expand and enhance the upper bounds of aquascaping, offering a template applicable to diverse artistic paths.

We propose a novel method named Aquascape Generation based on Stable Diffusion (AG-SDM) Models~\cite{ref3,ref4} with Low-Rank Adaptation (LoRA)~\cite{ref5} or AG-SDM, to provide guidance for artistic creation (Video S1). Our method utilizes textual prompts, basic line information, and additional cues to generate highly faithful images. It also supplies depth maps and editable meshes, offering additional guidance for artists in crafting underwater scenes. The contributions of our work can be summarized as follows:

\begin{itemize}
\item We propose AG-SDM in the Aquascaping domain, offering guidance for creating images with a seamless fusion of style and aesthetic structure through stable diffusion (SD).
\item We curate three distinct sizes of aquascaling datasets tailored to each size category to meet the diverse aquascaling landscape requirements within each size category.
\item We have designed an AGFID metric for evaluating the quality of underwater landscape image generation, which is evaluated using our trained Inception model.
\item We conducted comparative experiments with previous methods to validate that our AG-SDM is state-of-the-art (SOTA) in aquascape image generation, accompanied by detailed analyses and tailored solutions for specific scenarios.
\end{itemize}

%% file: sections/related.tex
\section{Related Works}
In recent years, numerous advancements have been made in artificial intelligence generated content (AIGC).~\cite{ref6,ref7,ref8} Notably, two prominent branches have garnered significant attention: Generative Adversarial Networks (GANs)~\cite{ref9} and Diffusion Models (DMs).~\cite{ref2}

\subsection{Generative adversarial networks}
Generative Adversarial Networks (GANs)~\cite{ref9} have emerged as versatile tools with broad applications in aesthetics, architecture, and design. Basically, GANs comprise two neural networks: a generator and a discriminator, engaged in a minimax game to craft realistic data samples. Within the aesthetic domain, GANs find extensive use in image generation, style transfer, and artistic creation. Notably, StarGAN~\cite{ref10} is proposed as a unified GAN architecture designed for multi-domain image-to-image translation, facilitates seamless transformations across diverse aesthetic styles. Besides, Creative Adversarial Networks (CAN) employ an innovative approach to art generation by learning styles and deviating from conventional style norms.~\cite{ref11} For the architectural design, GANs are invaluable for urban planning, scene generation, and virtual reality simulations. As GAN-based methods, some works explores the application of GANs in generating city street scenes, offering valuable insights for urban planners and architects. Additionally, a three-dimensional (3D) generative adversarial modeling approach~\cite{ref12} is given to learn a probabilistic latent space of object shapes, facilitating the generation of diverse architectural forms.

Moreover, Generative Adversarial Networks (GANs) have proven instrumental in product design, creative exploration, and style generation. Notably, StyleGAN2~\cite{ref13} has been introduced for high-resolution image generation, empowering designers to create lifelike product prototypes and visualizations with realism. Besides, GANs have demonstrated their prowess in fostering creative exploration within the design domain, demonstrating their potential to generate innovative design concepts and redefine the boundaries of traditional design practices.~\cite{ref11}

Despite the strides made in utilizing GANs across aesthetic, architectural, and design domains, there are several challenges exist, encompassing issues related to data diversity, training stability, and interpretability of generated outputs.

\subsection{Diffusion models}
The diffusion model (DM) has exhibited outstanding performance in image generation tasks, surpassing Generative Adversarial Networks (GANs) in various areas, especially for image synthesis. Its capacity to preserve the semantic structure of data grants it immunity from mode collapse. However, it may encounter fine-grained complexities in image data that are challenging to detect, and training demands substantial computational resources in terms of memory and time costs, constraining its widespread application. Through the refinement of the diffusion model iteration, the Stable Diffusion Model (SDM)~\cite{ref3} has evolved. In contrast to the conventional diffusion model, SDM does not directly manipulate images but instead operates within latent space. By condensing the original data into a more compact space, SDM enables U-Net to seamlessly introduce and eliminate noise in low-dimensional representations. This enhancement markedly enhances the diffusion model's versatility.

Several studies have highlighted the substantial utility of the SDM in supporting professionals across diverse domains, including architectural design,~\cite{ref14} advertising content,~\cite{ref15} landscape design, and concept map rendering. This noteworthy contribution emphasizes the indispensable value of this model, urging further exploration and integration into pertinent professional practices.

%% file: sections/method.tex
\section{Method}
Our goal is to employ diffusion models for generating aquascaping images. Our approach effectively produces images corresponding to input specifications, leveraging straightforward text prompts for style and specific requirements. Additionally, it employs simple strokes to depict immutable elements or structures in the generated images. In Section 3.1, we establish the foundational framework and network structure for our method. Subsequently, we delves into the intricacies of the design in Section 3.2, providing a detailed explanation of our AG-SDM.

\begin{figure*}[!tp]
\centering
\includegraphics[width=\linewidth,height=0.79\textheight,keepaspectratio]{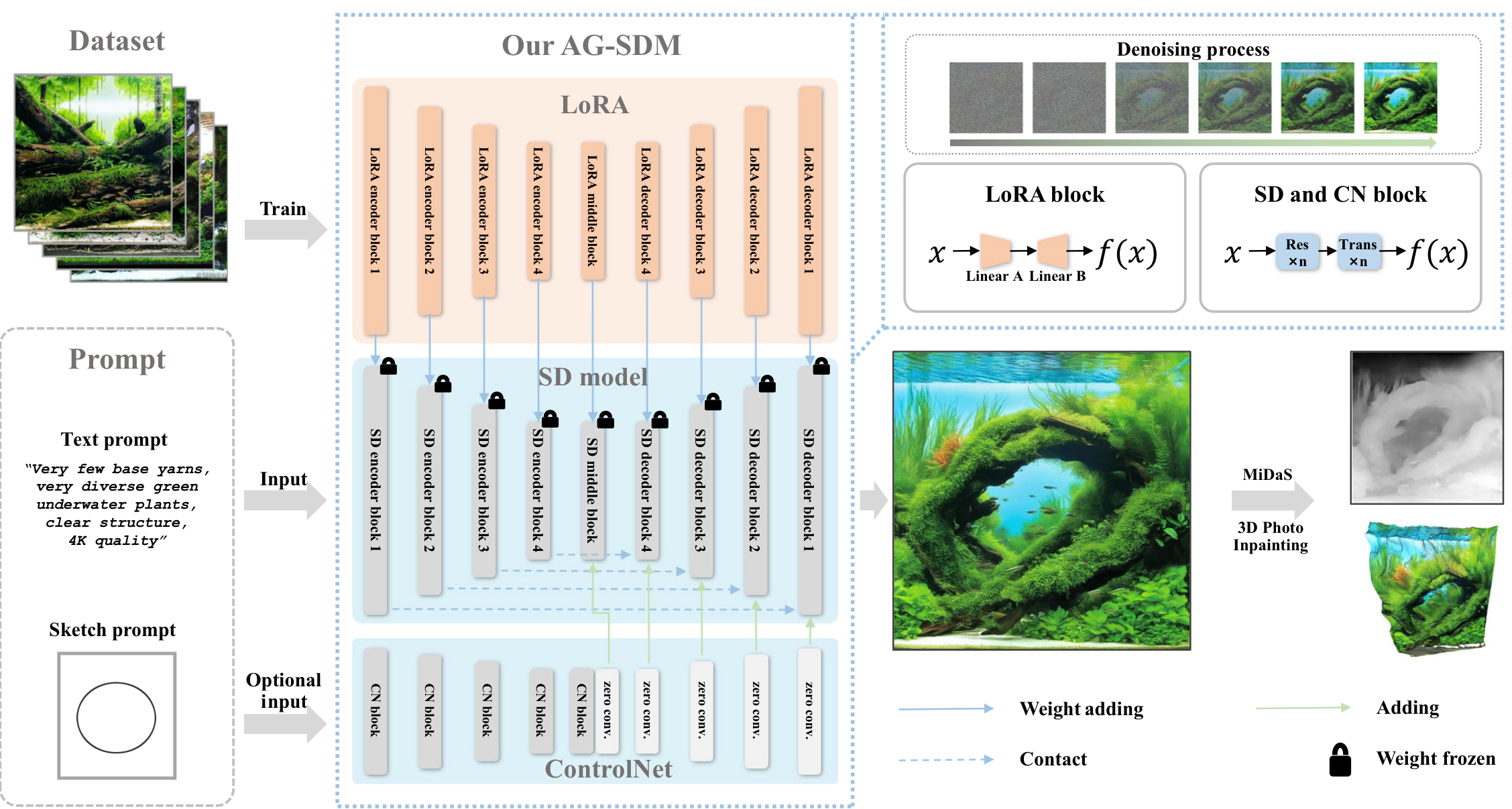}
\caption{The pipeline of our method. We utilize the trained our Aquascape generation based on stable diffusion models (AG-SDM) model to finetuning stable diffusion models (SDMs) for aquascape image generation. Additionally, inputting simple strokes to the ControlNet model adjusts the generated image's overall structure.}\label{fig:2}
\end{figure*}

\subsection{Pipeline}
The pipeline of our AG-SDM is illustrated in Figure~\ref{fig:2}. We employ the SDM as the backbone network and LoRA block to control the style of aquascaping image generation. We further use ControlNet to assist artists in generating diverse underwater landscapes based on immutable materials.

\subsection{Details of our AG-SDM}
\subsubsection{Backbone network--SD model}
The DM~\cite{ref2} is a probabilistic approach aimed at understanding the inherent data distribution $p(x)$ by progressively eliminating noise from variables, following a normal distribution. In essence, the DM can be envisioned as a series of ``T'' denoising autoencoders arranged in a reverse Markov chain framework, where time steps are denoted as $t=1,\ldots,T$. This methodology facilitates the systematic refinement of the data representation, allowing for a more nuanced understanding. As illustrated by the expression involving $\epsilon_\theta$ below, DM is specifically designed to iteratively improve the fidelity of sampled variables derived from a normal distribution. This iterative enhancement process plays a crucial role in obtaining a more accurate estimation of the target distribution $p(x)$, contributing to the overall effectiveness of the model. The loss function of the diffusion model is specified by Equation~\eqref{eq:1}.

\begin{equation}
L_{\mathrm{DM}}=\mathbb{E}_{x,\epsilon\sim\mathcal{N}(0,1),t}
\left[\|\epsilon-\epsilon_\theta(x_t,t)\|_2^2\right].
\label{eq:1}
\end{equation}
For the SDM, the loss function is exclusively dependent on latent vectors rather than the pixel space. This involves substituting elements in the pixel space, represented as $x$, with latent vectors $\varepsilon(x)$, and substituting the state at time $t$, $x_t$, with the latent state of the denoising U-Net at time $t$, $z_t$. This transformation results in the loss function for the SDM, as given in Equation~\eqref{eq:2}:

\begin{equation}
\begin{split}
L_{\mathrm{SDM}}={}&\mathbb{E}_{\varepsilon(x),y,\epsilon\sim\mathcal{N}(0,1),t}\!\left[
\|\epsilon-\epsilon_\theta(z_t,t)\|_2^2\right],
\end{split}
\label{eq:2}
\end{equation}
where $\sigma$ denotes the denoising function, and $\mathbb{E}_{z_1,\ldots,z_T\sim p_{\mathrm{data}}(z)}$ represents the expectation over the latent variables sampled from the data distribution.

\subsubsection{LoRA block}
LoRA~\cite{ref5} is an efficient fine-tuning technique, aimed at tailoring large-scale models to specific tasks and datasets. Previous researches have suggested that over-parameterized large models often possess lower intrinsic dimensions. The underlying principle of LoRA is rooted in the observation that weight adjustments during model fine-tuning exhibit lower intrinsic ranks or dimensions. Large models, initially trained to capture generalizable representations of their domain with zero-shot accuracy---such as language proficiency for LLMs, audio + language fusion for Whisper, or visual understanding for image generation models---typically undergo low-rank weight updates when adapted to specific tasks or datasets. Specifically, considering $W_{n\times k}$ as the weights of a single layer and $\Delta W_{n\times k}$ as the changes in weights during the model adaptation process, $\Delta W_{n\times k}$ may manifest as a low-rank matrix for a concrete dataset:

\begin{equation}
\operatorname{rank}(\Delta W_{n\times k})\ll\min(n,k).
\label{eq:3}
\end{equation}
\begin{figure}[!t]
\centering
\includegraphics[width=0.66\linewidth,height=0.79\textheight,keepaspectratio]{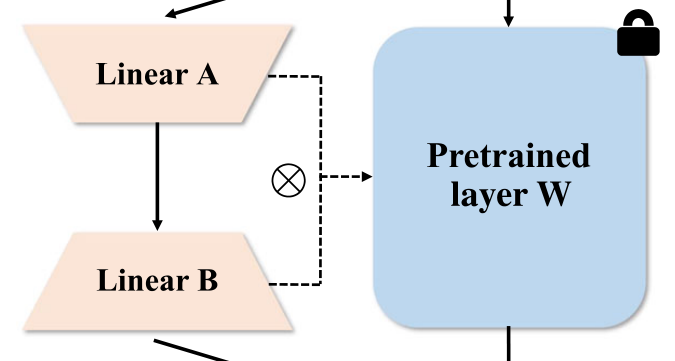}
\caption{Detailed module collaboration of Aquascape Generation based on Stable Diffusion (AG-SDM) with stable diffusion.}\label{fig:3}
\end{figure}

In our AG-SDM, the LoRA block is strategically applied to the pretrained SDM to steer the model away from generating aquascaping images. The number of LoRA blocks aligns with that of the pretrained SD model. Each LoRA block incorporates a downsample linear layer denoted as A and an upsample linear layer denoted as B. These layers are employed to confine the image generation to the annotated images, ensuring minimal computational overhead as shown in Figure~\ref{fig:3}, in which $W\in\mathbb{R}^{d\times d}$, $A\in\mathbb{R}^{d\times r}$, $W\in\mathbb{R}^{r\times d}$, and r represents the low-rank parameter, with a default value of 4. Following the fine-tuning, the trained A and B are reintegrated into W, resulting in $\widetilde W=W+BA$, where BA denotes the trained low-rank matrix, and $\widetilde W$ signifies the ultimate SDM parameters influenced by the LoRA block.

The main parameter that affects the size of LoRA during training is the network dim. Our AG-SDM was trained using the network dim 32 on SD1.5 and 128 on SDXL, respectively.

\subsubsection{ControlNet block}
ControlNet~\cite{ref16} is an innovative model designed to enhance the controllability of the SDM by amplifying its content adaptability. During the training phase, ControlNet ensures stability in the weights of the base SDM by duplicating both the encoder and middle block of SDM, while subsequently unfreezing them. These duplicated components are then seamlessly integrated using zero convolution. To prevent any disruption caused by the random noise in the initial fine-tuning process, parameter values are gradually increased from zero. This approach offers the semantic knowledge acquired by the frozen SDM while adapting to new conditions. By leveraging ControlNet block, we can effectively tailor the output of the SDM to specific requirements without compromising its fundamental semantic integrity.

\begin{figure}[!t]
\centering
\includegraphics[width=0.66\linewidth,height=0.79\textheight,keepaspectratio]{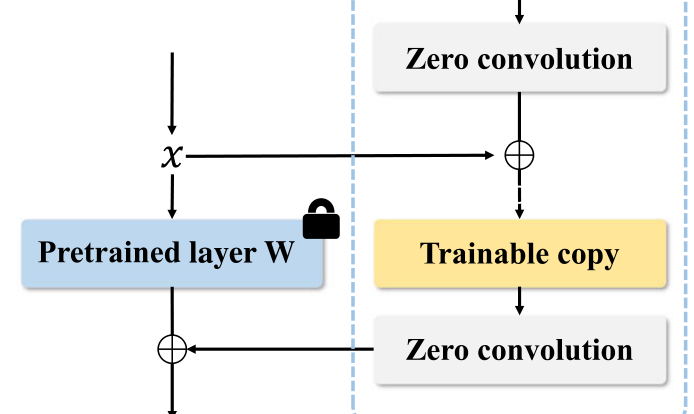}
\caption{ControlNet's operational procedure. Upon receiving feature map x as input and generating another feature map y, integrating a ControlNet into this process entails isolating the original block and generating a trainable duplicate. Subsequently, these two blocks are linked via zero convolution layers, consisting of 1 \ensuremath{\times} 1 convolutions with initialized weights and biases set to zero.}\label{fig:4}
\end{figure}

Convolution layers were pivotal in this process. As illustrated in Figure~\ref{fig:4}, the encoder section was an exact replica of the pretrained model, and the output of the zero convolution was integrated into the feature map of the initial pipeline. In this context, zero convolution denotes that the weights were initialized to 0, preserving the integrity of the production-ready diffusion models. Consequently, ControlNet block could facilitate the tailored annotation-to-image generation with pixel-level precision.

During the inference phase, both the pretrained weights of the SDM and the finetuned ControlNet weights play crucial roles. However, compared to solely utilizing the original SDM, incorporating SD v1-5 with ControlNet checkpoints necessitates approximately 700 million parameters, resulting in increased memory costs during inference. Nevertheless, the process of switching ControlNet parameters becomes simplified when accommodating different conditions, thereby streamlining the deployment of multiple ControlNet weights within a single application. The ControlNet block exhibits versatility in handling inputs from specific features such as Canny, Depth, Openpose, Normal, Seg, Scribble, Mlsd, Hed, among others, totaling 15 distinct conditions. This flexibility allows for tailored adjustments based on various input characteristics, thereby enhancing the overall adaptability and performance of the model across diverse scenarios.

%% file: sections/experiments.tex
\section{Experiment}
We conduct all the experiments on Ubuntu 20.04, utilizing two Intel(R) Xeon(R) Gold 6226R CPUs, each equipped with 64 logical cores, along with four NVIDIA RTX A6000 GPUs.

\subsection{Datasets}
\begin{figure*}[!tp]
\centering
\includegraphics[width=\linewidth,height=0.79\textheight,keepaspectratio]{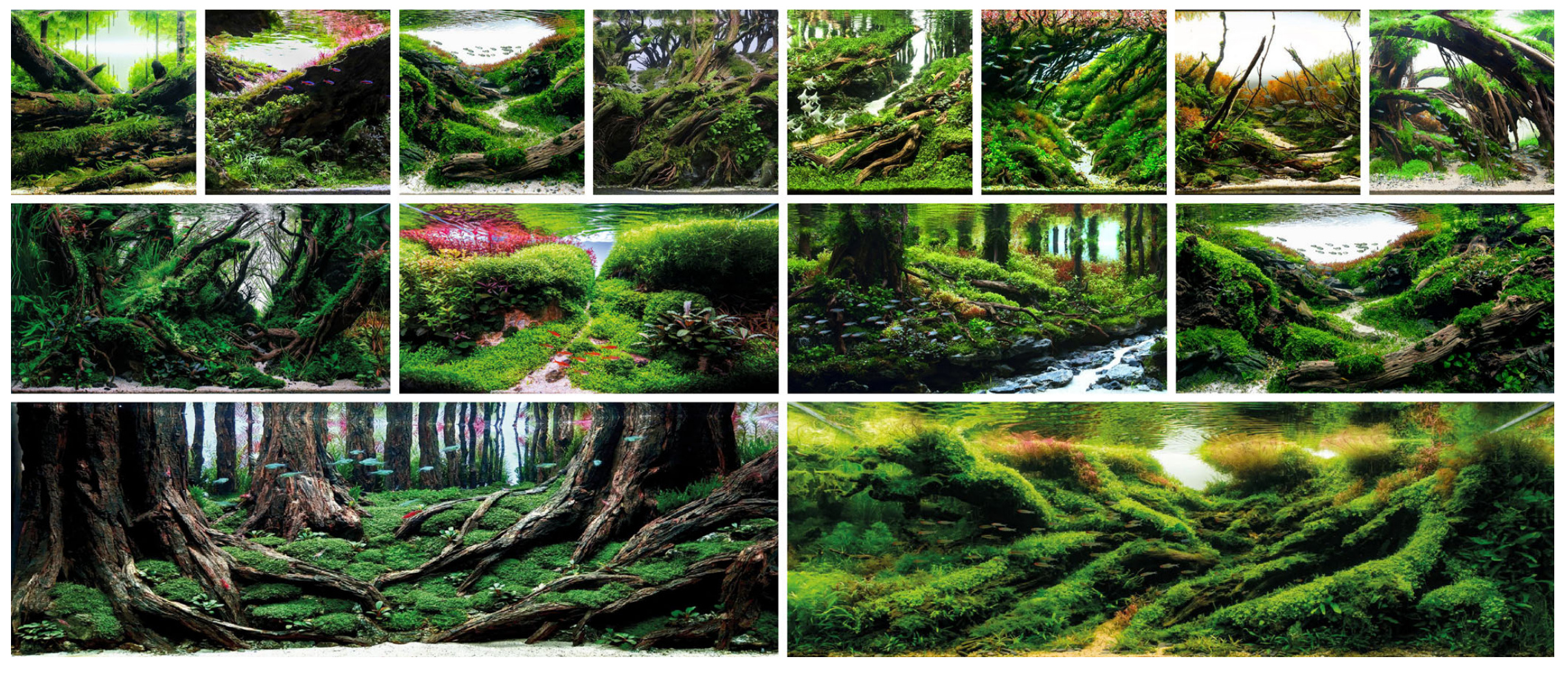}
\caption{Example graphs of three datasets. Because the size of aquariums usually has multiple proportions, we created three datasets with ratios of 1:1 (top line), 2:1 (middle line), and 3:1 (bottom line) based on the size ratios of aquariums used in three aquarium competitions IIAC1x1, IAPLC2x1, and ITAC3x1, respectively.}\label{fig:5}
\end{figure*}

To enhance the quality and aesthetic appeal of our trained models, we meticulously curated three image collections sourced from the prize-winning entries of prestigious competitions: the International Aquascaping Contest (IIAC), the International Aquatic Plants Layout Contest (IAPLC), and the Italian Aquascaping Contest (ITAC). These collections consist of a total of 171 images with varying resolutions. The IIAC dataset comprises 28 images with a resolution of 512\ensuremath{\times}512 pixels, the IAPLC dataset includes 31 images with a resolution of 1400\ensuremath{\times}700 pixels, while the ITAC dataset contains 112 images with a resolution of 1800\ensuremath{\times}600 pixels. Subsequently, we meticulously annotated these collections using scripts provided by Kohya Colab, resulting in the formation of three distinct datasets: IIAC1x1, IAPLC2x1, and ITAC3x1. Examples from these datasets are illustrated in Figure~\ref{fig:5}. The aquascaping images within these datasets exhibit an exceptionally high level of aesthetic value. While primarily employed for training our AG-SDM model, we anticipate these datasets to act as a catalyst for training models with broader artistic styling capabilities. By leveraging the diverse and artistically rich content within these datasets, we aim to inspire creativity in other fields.

\subsection{Comparison}
We performed the LoRA fine-tuning with a batch size of 16 and approximately 4000 training steps on IIAC1x1 dataset for SD1.5 and SDXL.

Given the common non-1\ensuremath{\times}1 aspect ratios of tanks, our goal is to evaluate the generation performance of the SD model across various scales. To accomplish this, we train our AG-SDM on SDXL using the ITAC3x1 dataset. This dataset features images with a distinctive 3:1 aspect ratio, recognized for its substantial architectural and artistic significance. The training procedure entails employing a batch size of 4, utilizing the prodigy trainer, and implementing a cosine learning rate schedule, conducting two epochs with approximately 900 training steps.

\begin{figure*}[!tp]
\centering
\includegraphics[width=\linewidth,height=0.79\textheight,keepaspectratio]{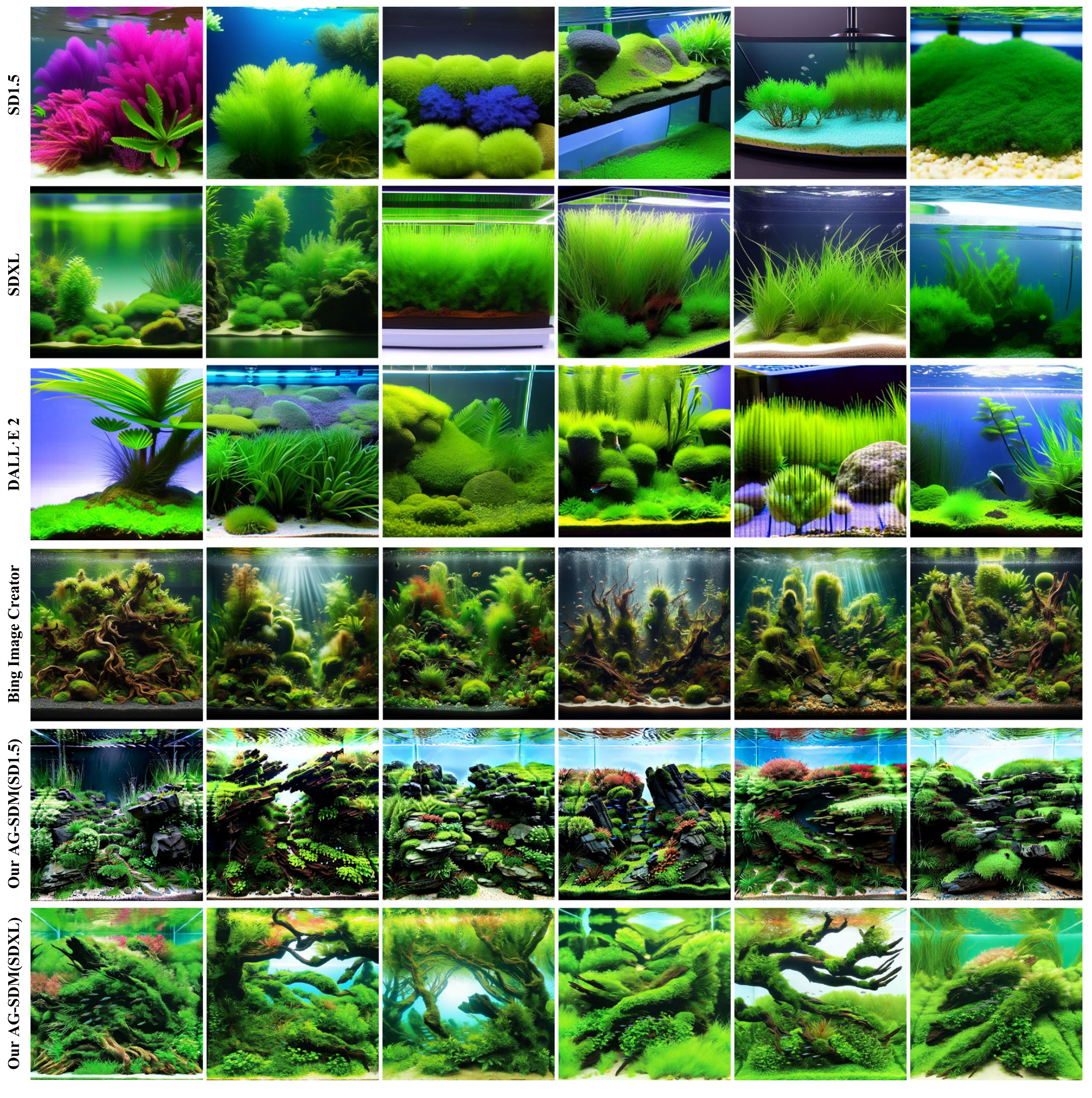}
\caption{Qualitative comparison results. A comparative analysis was conducted between the prevailing state-of-the-art (SOTA) methodology and our novel Aquascape generation based on stable diffusion models (AG-SDM). We generated six sets of images by controlling for identical textual prompts and random seeds. Our AG-SDM demonstrates superior authenticity and precision compared to prior methods.}\label{fig:6}
\end{figure*}

\begin{figure*}[!tp]
\centering
\includegraphics[width=\linewidth,height=0.79\textheight,keepaspectratio]{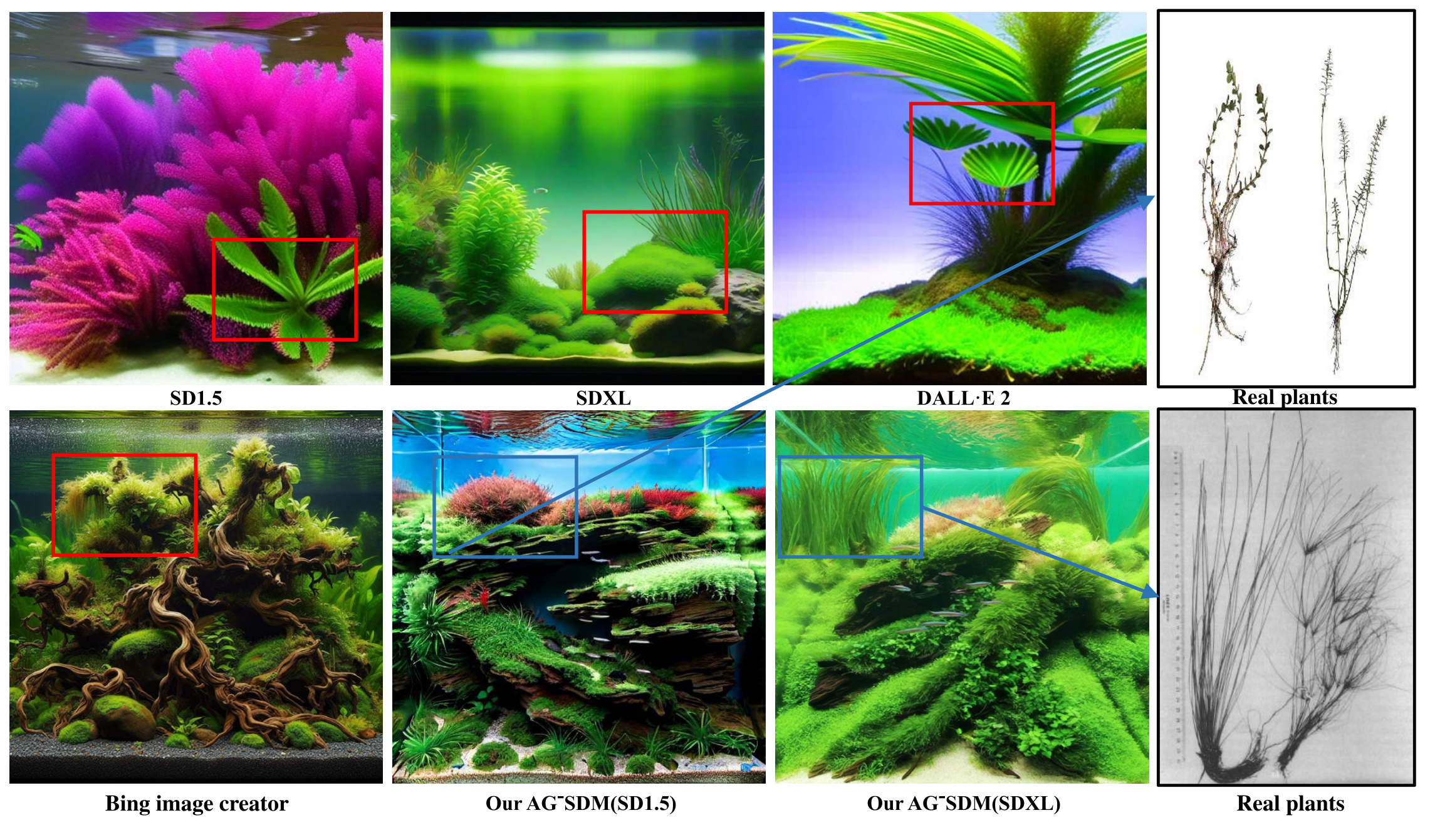}
\caption{A set of qualitative comparative results. Blue boxes indicate that our method consistently identifies corresponding real-world plant categories. Red boxes signify lower fidelity in other methods, rendering it challenging to identify real-world counterparts.}\label{fig:7}
\end{figure*}

We initially conducted qualitative comparative experiments involving SD1.5,~\cite{ref3} SDXL,~\cite{ref4} and two previous methodologies (DALLE2~\cite{ref17} and Bing Image Creator~\cite{ref18}), as shown in Figure~\ref{fig:6}. Figure~\ref{fig:7} shows a set of comparative results, demonstrating that our AG-SDM successfully generates plant species that closely resemble real-world counterparts (sometimes distinct in their aquatic leaf morphologies~\cite{ref19,ref20}), with the generated angles exhibiting a high degree of standardization, outperforming alternative methodologies in this regard. The results manifest the superiority of our AG-SDM over previous methods across diverse metrics, encompassing structural fidelity, color representation, and realism. The evaluation index for evaluating the quality of generated images is Fr\'{e}chet Inception Distance~\cite{ref21} (FID). However, due to the unique characteristics of aquascape imagery, a conspicuous negative correlation is observed between FID values computed for general generated images and those specifically for aquascape images. Consequently, we crafted a specialized inception model tailored to the nuances of aquascape datasets to ensure precise Aquascape Generation FID (AGFID) assessment. The quantified outcomes of this specialized model are delineated in Table~\ref{tab:comparison}. We provide AGFID scores, CLIP~\cite{ref22,ref23} text-image scores, and CLIP aesthetics scores for all methods.

\begin{table*}[!t]
\centering
\caption{Quantitative results for image generation with 25 sampling steps of SD1.5, SDXL, and these two models combined with our AG-SDM.}
\label{tab:comparison}
\begin{tabular}{lrrr}
\toprule
Methods & AGFID ($\downarrow$) & CLIP-score ($\uparrow$) & CLIP-aes. ($\uparrow$) \\
\midrule
SD1.5~\cite{ref3} & 746.94 & 28.40 & 4.30 \\
SDXL~\cite{ref4} & 691.72 & 31.52 & 5.71 \\
DALLE2~\cite{ref17} & 551.29 & 26.11 & 3.16 \\
Bing image creator~\cite{ref18} & 415.87 & 27.75 & 4.48 \\
Our AG-SDM (SD1.5) & 320.84 & 29.88 & 5.24 \\
Our AG-SDM (SDXL) & \textbf{208.15} & \textbf{33.17} & \textbf{6.79} \\
\bottomrule
\end{tabular}
\end{table*}
\subsection{Ablation study}
\begin{figure*}[!tp]
\centering
\includegraphics[width=\linewidth,height=0.79\textheight,keepaspectratio]{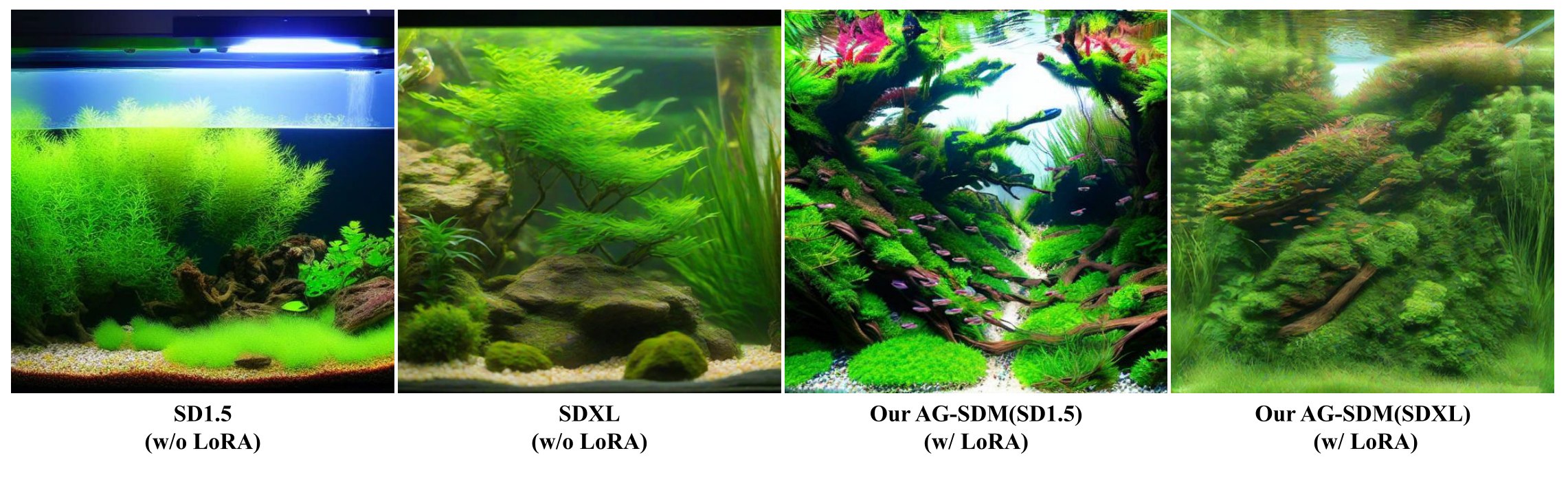}
\caption{Results of ablation experiments. it demonstrated qualitative findings regarding the utilization of low-rank adaptation (LoRA) in our Aquascape generation based on stable diffusion models (AG-SDM) (SD1.5) and AG-SDM (SDXL).}\label{fig:8}
\end{figure*}

To assess the effectiveness of our LoRA block, we conducted ablation experiments on two sets of our AG-SDM models: AG-SDM (SD1.5) and AG-SDM (SDXL). The qualitative results shown in Figure~\ref{fig:8} demonstrate a notable enhancement in generated image quality attributable to our LoRA block.

\begin{figure*}[!tp]
\centering
\includegraphics[width=0.92\linewidth,height=0.79\textheight,keepaspectratio]{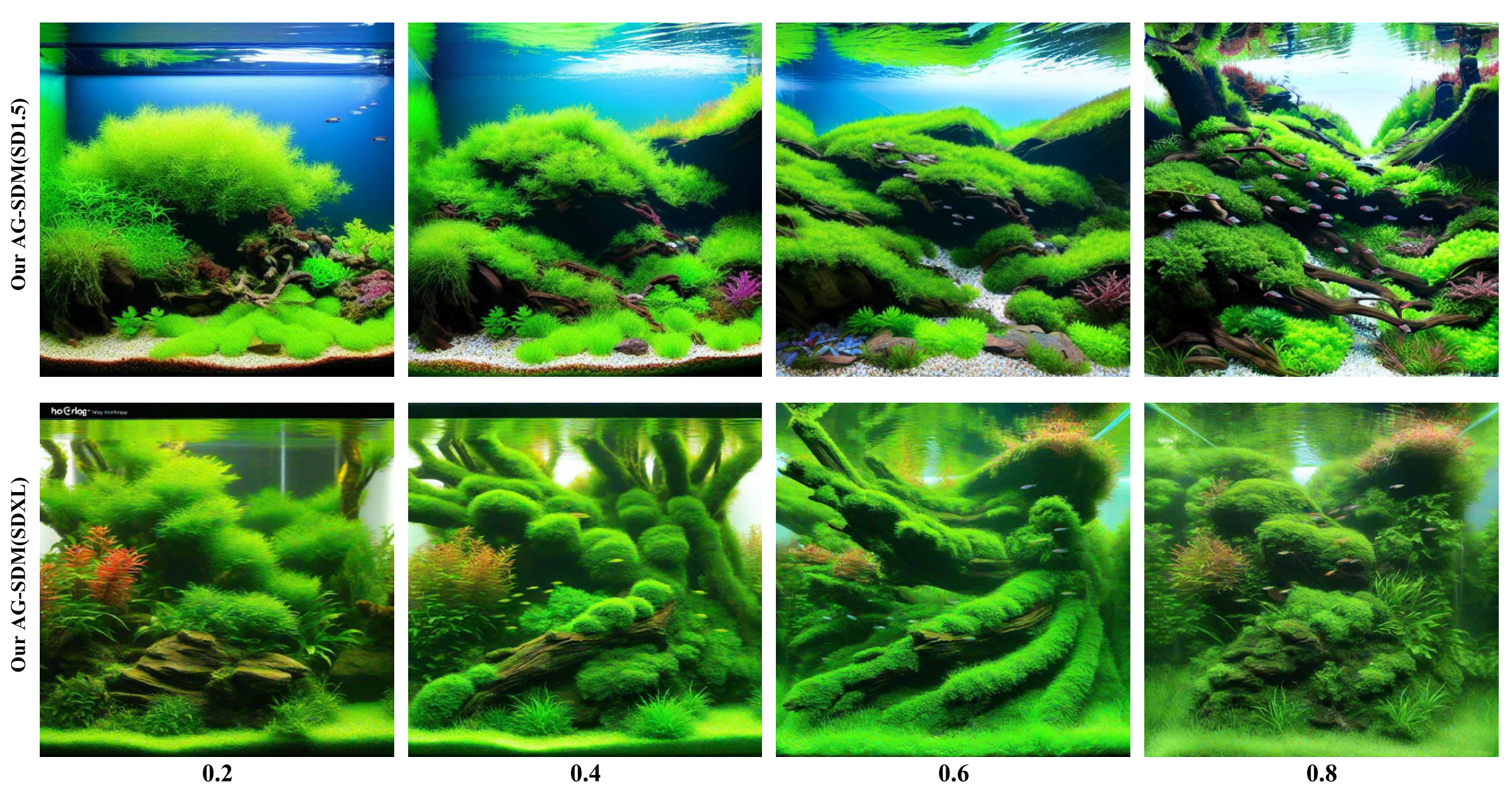}
\caption{Qualitative ablation results. We employed linearly increasing low-rank adaptation weights for both our Aquascape generation based on stable diffusion models (AG-SDM) (SD1.5) and our AG-SDM (SDXL) to validate its effectiveness.}\label{fig:9}
\end{figure*}

Additionally, we also employed different truncation LoRA block weight thresholds (0.2, 0.4, 0.6, 0.8) on our AG-SDM using fixed and unfixed seed configurations. The results are illustrated in Figure~\ref{fig:9}. It is noteworthy that a significant trend was observed, wherein an increase in truncation values corresponds to a substantial improvement in the authenticity and aesthetic quality of the generated aquascaping images.

\subsection{Controlled generation with sketches}
\begin{figure*}[!tp]
\centering
\includegraphics[width=0.91\linewidth,height=0.79\textheight,keepaspectratio]{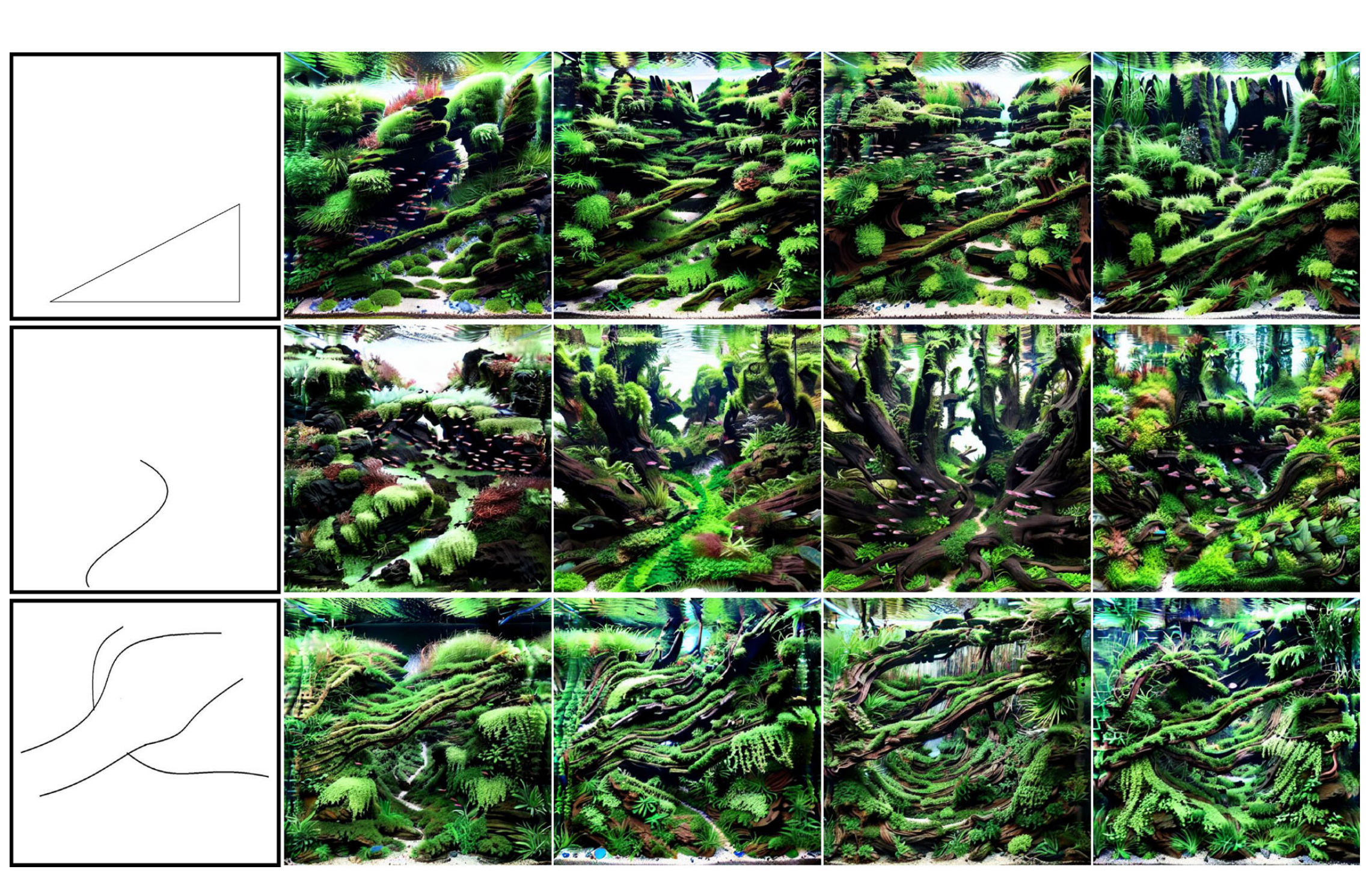}
\caption{Controlling generation via simple sketches with our ControlNet block. It illustrates four types of simple strokes for aquascaping design. The first type serve as sources of creative inspiration through minimalist compositions. The second type emphasizes highlighting visual elements and directing visual focus within the design. Finally, the last type involves incorporating diverse elements, such as sunken wood, to expand designers' creative possibilities.}\label{fig:10}
\end{figure*}

As illustrated in Figure~\ref{fig:10}, we employed simple lines and controlled the generated outcomes through our ControlNet block. Our LoRA block is capable of discerning the characteristics of sunken wood structures and stone structures when under control, which is crucial for design when materials are limited. This capability is particularly valuable in scenarios where designers have limited ability to modify natural materials such as stones and wood. This not only significantly enhances the rationality of image generation but also introduces a certain degree of artistic transformation on this foundation, offering inspiration to designers. Furthermore, by incorporating controlled linear art into the process, our model facilitates a more nuanced understanding of how different material characteristics visually interact, thereby expanding creative possibilities for designers working with limited materials such as sunken wood, landscape stone, and so forth.

\subsection{3D visualization enhancement}
\begin{figure*}[!tp]
\centering
\includegraphics[width=0.96\linewidth,height=0.79\textheight,keepaspectratio]{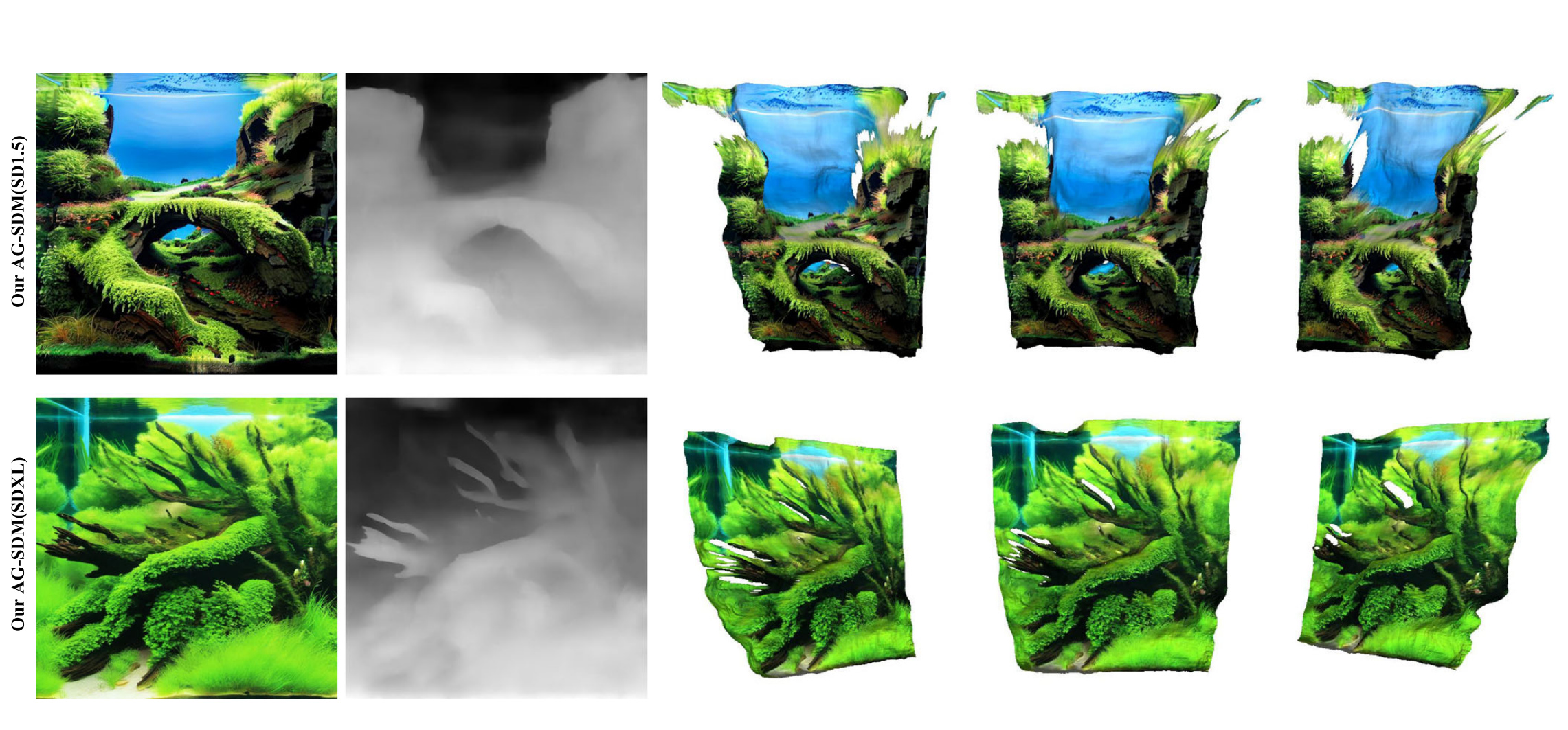}
\caption{Depth maps and three-dimensional meshes generated using our Aquascape generation based on stable diffusion models (AG-SDM) (SD1.5) and AG-SDM (SDXL). We employ the Midas model for extracting grayscale images, followed by the utilization of 3D mapping to further generate editable meshes.}\label{fig:11}
\end{figure*}

To further assist designers in underwater landscaping, we have extended our generation process. Initially, we utilized the Midas model~\cite{ref24} to produce depth information based on the generated outcomes. Subsequently, we employed the 3d photo inpainting outlined in AdelaiDepth~\cite{ref25} to generate editable meshes and 3D video results (Figure~\ref{fig:11}). This additional step enhances the clarity of the aquascaping structure and significantly accelerates the creative process. By integrating these methodologies, designers can acquire a more comprehensive understanding of the spatial characteristics of aquascaping, allowing for more efficient and precise design iterations.

%% file: sections/analysis.tex
\section{Analysis}
\subsection{Diversity of generated images}
\begin{figure*}[!tp]
\centering
\includegraphics[width=\linewidth,height=0.79\textheight,keepaspectratio]{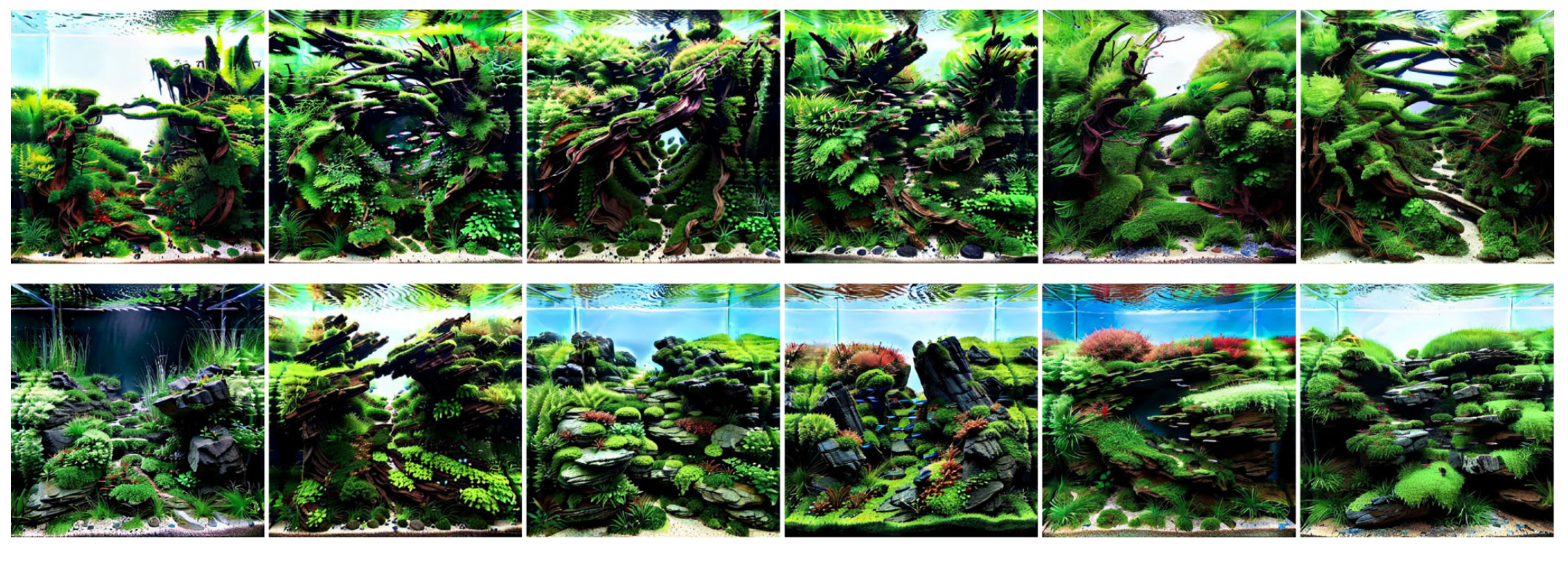}
\caption{Qualitative generation results of our Aquascape generation based on stable diffusion models (AG-SDM) (SD1.5). The input text prompts are: ``Aquascaping, Very few base yarns, very diverse green underwater plants, Dutch underwater style, clear structure, and 4K quality.''}\label{fig:12}
\end{figure*}

As illustrated in Figure~\ref{fig:12}, we used a fixed prompt (Aquascaping, Very few base yarns, very diverse green underwater plants, Dutch underwater style, clear structure, 4K quality) to generate images by our AG-SDM (SD1.5) with random seeds.

Upon an exhaustive analysis of collaborative outputs using our AG-SDM (SD1.5) under predetermined prompts, our experiments reveal pronounced disparities in landscape aesthetics, material utilization, and adherence to structural principles. This discernment holds significance, guiding artists in the intricacies of the aquascaping design and emphasizing the pivotal role of technological advancements in the creative process.

Figure~\ref{fig:12} shows results generated from a fixed prompt random seed. The first row features scenes with sunken wood structures, while the second row employs various stone types for landscaping.

\subsection{Impact of the aspect ratio of the generated image}
Aquascaping displays diverse structures and aesthetics due to container proportion variations across different aspect ratios. Models must adapt effectively to this variability. Our AG-SDM(SD1.5) has scalability limitations compared to our more robust AG-SDM (SDXL), notably evident when trained on our dataset ITAC3x1.

\begin{figure*}[!tp]
\centering
\includegraphics[width=\linewidth,height=0.79\textheight,keepaspectratio]{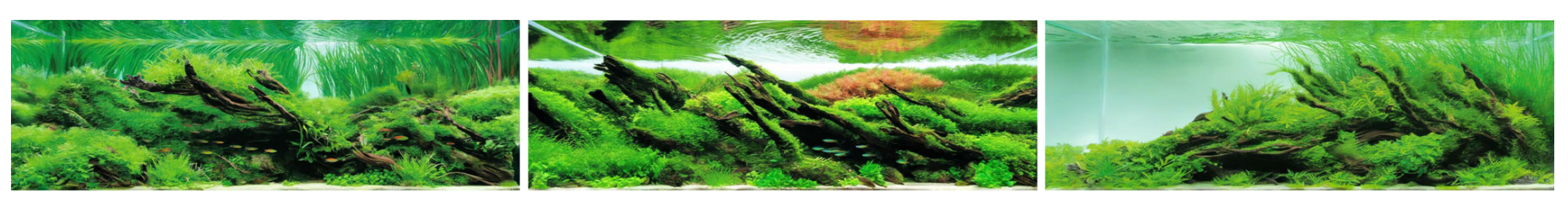}
\caption{Qualitative generation results of our AG-SDM (SDXL). We fix textual descriptions and generate three images with large aspect ratios using random seeds. It can be observed that the scenes exhibit natural harmony and possess extremely high realism.}\label{fig:13}
\end{figure*}

When training our AG-SDM (SD1.5) on ITAC3x1, we observed high-quality and diverse generated images (Figure~\ref{fig:13}). This highlights the utility of our AG-SDM for artists and aquascaping enthusiasts. Coupled with ITAC3x1's diversity, our AG-SDM's adaptability enables faithful aquascaping designs across aspect ratios, catering to enthusiasts' multifaceted demands.

Besides, our AG-SDM(SDXL) excels in understanding landscape materials compared to our AG-SDM(SD1.5), because AG-SDM(SDXL) better identifies aquatic plants and understands CO2 and light needs. For instance, Rotala rotundifolia, needing higher CO2 and light, is well-distributed and positioned in the upper landscape, showing more reasonable allocation than our AG-SDM(SD1.5).

\subsection{Impact of different text prompts}
Given the challenging nature of acquiring datasets, the LoRA block trained on our dataset currently displays limited directive capabilities when responding to pure textual prompts, particularly in specifying styles, making achieving such targets difficult. In subsequent stages, we plan to broaden the dataset to augment the model's perception and understanding of various styles.

%% file: sections/conclusion.tex
\section{Conclusion}
We propose AG-SDM for aquascaping, guiding the creation of seamlessly-styled underwater landscape images through SD. We curate three dataset sizes tailored to specific aquascaping landscape requirements, and employ our AGFID metric to evaluated with our AG-SDM, in which our AG-SDM (SD1.5) excels in overall coherence when generating square images, while our AG-SDM(SDXL) is better suited for conditions with large aspect ratios. Extensive experiments validate that our AG-SDM can achieve state-of-the-art performance in aquascape image generation. In practice, our AG-SDM provides designers with guidance for expanding stylistic diversity within material constraints.

\section*{Acknowledgments}
This work was supported by National Natural Science Foundation of China (Nos. 62376271, U22B2034, 62172416, 62365014, 62162414, and 52175493), Beijing Natural Science Foundation No. JQ23014, and the Open Project Program of State Key Laboratory of Virtual Reality Technology and Systems, Beihang University (number VRLAB2023B01).

\section*{Data Availability Statement}
Research data are not shared.

\section*{ORCID}
Muyang Zhang\enspace\href{https://orcid.org/0009-0008-3774-9417}{0009-0008-3774-9417}\par
Jinming Yang\enspace\href{https://orcid.org/0009-0000-6502-4634}{0009-0000-6502-4634}\par
Yuewei Xian\enspace\href{https://orcid.org/0009-0003-1129-7591}{0009-0003-1129-7591}\par
Wei Li\enspace\href{https://orcid.org/0009-0007-7675-3550}{0009-0007-7675-3550}\par
Jiaming Gu\enspace\href{https://orcid.org/0009-0009-7493-1485}{0009-0009-7493-1485}\par
Weiliang Meng\enspace\href{https://orcid.org/0000-0002-3221-4981}{0000-0002-3221-4981}\par
Jiguang Zhang\enspace\href{https://orcid.org/0000-0002-8212-1361}{0000-0002-8212-1361}\par
Xiaopeng Zhang\enspace\href{https://orcid.org/0000-0002-0092-6474}{0000-0002-0092-6474}\par

%% file: sections/biographies.tex
\section*{Author Biographies}
\noindent\begin{minipage}[t]{0.22\columnwidth}
\vspace{0pt}\includegraphics[width=\linewidth]{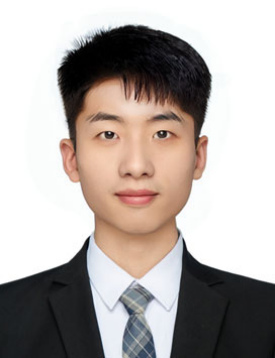}\end{minipage}\hfill
\begin{minipage}[t]{0.74\columnwidth}\vspace{0pt}\small \textbf{Muyang Zhang} received the B.S. degree in Mechanical Design, Manufacture and Automation from Harbin Engineering University, China, in July 2021. He is currently an M.S. student majoring in Computer Application Technology in the State Key Laboratory of Multimodal Artificial Intelligence Systems, Institute of Automation, Chinese Academy of Sciences, Beijing, China. His current research interests include computer vision and multimodal artificial intelligence.\end{minipage}\par\medskip

\noindent\begin{minipage}[t]{0.22\columnwidth}
\vspace{0pt}\includegraphics[width=\linewidth]{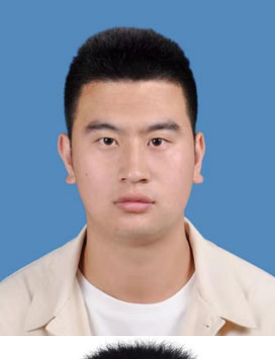}\end{minipage}\hfill
\begin{minipage}[t]{0.74\columnwidth}\vspace{0pt}\small \textbf{Jinming Yang} received his bachelor's degree from Huazhong University of Science and Technology in 2023. Now he is studying for master's degree in State Key Laboratory of Multimodal Artificial Intelligence System in Institute of Automation, Chinese Academy of Sciences under the guidance of Meng Weiliang.\end{minipage}\par\medskip

\noindent\begin{minipage}[t]{0.22\columnwidth}
\vspace{0pt}\includegraphics[width=\linewidth]{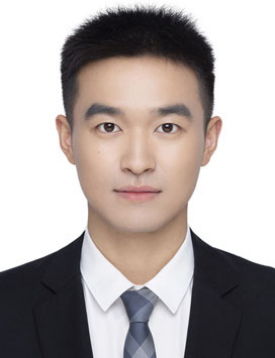}\end{minipage}\hfill
\begin{minipage}[t]{0.74\columnwidth}\vspace{0pt}\small \textbf{Yuewei Xian} received the B.S. degree in aircraft design and engineering from Northwestern Polytechnical University, Xi'an, China, in 2021. He is currently pursuing the M.S. degree with the College of Aerospace Technology and Engineering, National University of Defense Technology, Changsha, China. His research interests include artificial intelligence image recognition and DRL intelligent control.\end{minipage}\par\medskip

\noindent\begin{minipage}[t]{0.22\columnwidth}
\vspace{0pt}\includegraphics[width=\linewidth]{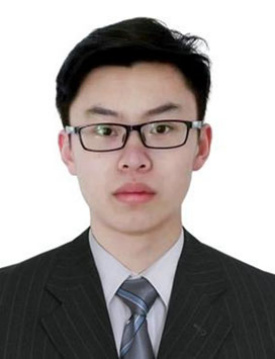}\end{minipage}\hfill
\begin{minipage}[t]{0.74\columnwidth}\vspace{0pt}\small \textbf{Wei Li} received the B.S. degree in Information Engineering from Jilin University, China, in July 2021. He is currently an M.S. student majoring in Computer Application Technology in the State Key Laboratory of Multimodal Artificial Intelligence Systems at the Institute of Automation, Chinese Academy of Sciences. His research interests include computer vision and multimodal artificial intelligence systems.\end{minipage}\par\medskip

\noindent\begin{minipage}[t]{0.22\columnwidth}
\vspace{0pt}\includegraphics[width=\linewidth]{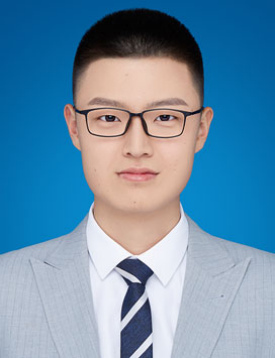}\end{minipage}\hfill
\begin{minipage}[t]{0.74\columnwidth}\vspace{0pt}\small \textbf{Jiaming Gu} received the B.S. degree in Computer Science and Technology from Shandong University, China, in July 2022. He is currently a M.S. student majoring in Computer Application Technology in National Laboratory of Pattern Recognition at Institute of Automation, Chinese Academy of Sciences. His research interests include computer vision and image processing.\end{minipage}\par\medskip

\noindent\begin{minipage}[t]{0.22\columnwidth}
\vspace{0pt}\includegraphics[width=\linewidth]{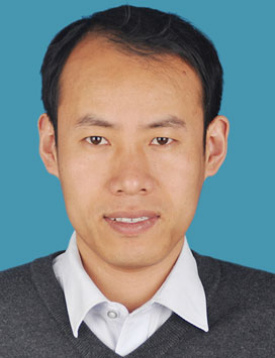}\end{minipage}\hfill
\begin{minipage}[t]{0.74\columnwidth}\vspace{0pt}\small \textbf{Weiliang Meng} received his PhD degree in Computer Application from the State Key Laboratory of Computer Science at the Institute of Software, Chinese Academy of Sciences, in 2010. He is currently an Associate Professor in the State Key Laboratory of Multimodal Artificial Intelligence Systems at the Institute of Automation, Chinese Academy of Sciences. His main research field includes artificial intelligence, computer vision, 3D scene analysis, 3D geometry processing, and computer graphics.\end{minipage}\par\medskip

\noindent\begin{minipage}[t]{0.22\columnwidth}
\vspace{0pt}\includegraphics[width=\linewidth]{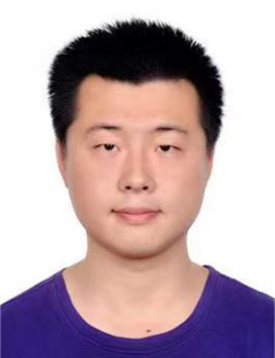}\end{minipage}\hfill
\begin{minipage}[t]{0.74\columnwidth}\vspace{0pt}\small \textbf{Jiguang Zhang}, Associate Professor, received his Ph.D. degree in Computer Science from Mysore University, India, in 2019. Postdoctoral fellow at the Institute of Automation, Chinese Academy of Sciences in 2020. He is currently employed at the National Key Laboratory of Multimodal Artificial Intelligence Systems, Institute of Automation, Chinese Academy of Sciences. His primary research focuses on 3D vision acquisition and perception, intelligent robotics, and unmanned driving.\end{minipage}\par\medskip

\noindent\begin{minipage}[t]{0.22\columnwidth}
\vspace{0pt}\includegraphics[width=\linewidth]{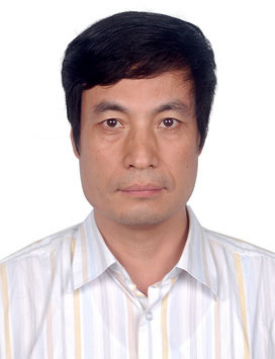}\end{minipage}\hfill
\begin{minipage}[t]{0.74\columnwidth}\vspace{0pt}\small \textbf{Xiaopeng Zhang} received the B.S. degree and M.S. degree in Mathematics from Northwest University, Xi'an, China, in 1984 and 1987, respectively, and the Ph.D. degree in Computer Science from the Institute of Software, Chinese Academy of Sciences, Beijing, China, in 1999. He is currently a Professor with the State Key Laboratory of Multimodal Artificial Intelligence Systems, Institute of Automation, Chinese Academy of Sciences, Beijing, China. His main research interests are computer graphics and computer vision.\end{minipage}\par\medskip

\section*{Supporting Information}
Additional supporting information can be found online in the Supporting Information section at the end of this article.